\documentclass[11pt]{article}

\usepackage[utf8]{inputenc}
\usepackage[T1]{fontenc}
\usepackage{mathptmx}
\usepackage[a4paper,margin=1in]{geometry}
\usepackage{amsmath,amssymb}
\usepackage{graphicx}
\usepackage{booktabs}
\usepackage{multirow}
\usepackage{xcolor}
\usepackage[numbers,sort&compress]{natbib}
\usepackage[font=small,labelfont=bf]{caption}
\usepackage{microtype}
\usepackage[colorlinks=true,linkcolor=blue!50!black,citecolor=blue!50!black,urlcolor=blue!50!black]{hyperref}
\usepackage{colortbl}
\newcommand{\ours}{\rowcolor{gray!12}}
\newcommand{\budget}[2]{\multicolumn{6}{c}{\textbf{#1}~($\downarrow$#2)}}
\newcommand{\budgetw}[2]{\multicolumn{11}{c}{\textbf{#1}~($\downarrow$#2)}}

\newcommand{\method}{StandIn}
\newcommand{\simf}{\mathrm{sim}}
\newcommand{\best}[1]{\textbf{#1}}
\newcommand{\second}[1]{\textit{#1}}

\title{\method{}: Restoring Position and Attention Mass in\\Training-Free Visual Token Pruning}
\author{
  Xia Guo\quad 
  Huilong Pi\thanks{Corresponding author}\\[4pt]
  Hunan University\\[4pt]
  Chang Sha, China\\[4pt]
  \texttt{\{guoxia,phl880217\}@hnu.edu.cn}
}
\date{}

\begin{document}
\maketitle

\begin{abstract}
Multimodal large language models (MLLMs) incur substantial inference costs because they process hundreds to thousands of visual tokens. Existing training-free pruning methods focus on which tokens to keep, but feed the kept tokens to the language model as if nothing had been removed. We show that this overlooks two side effects of pruning: the kept tokens lose their original positions, and the removed tokens take their share of the softmax with them, so the attention that the LLM pays to vision drops from 62\% to 26\% in the first layer of LLaVA-1.5-7B with 64 tokens. We propose \method{}, a training-free method in which each kept token \emph{stands in} for the tokens it replaces. \method{} selects tokens by coverage around query-relevant anchors, keeps them at their original positions, and adds a log-mass bias to their attention logits, calibrated without labels. Each correction alone lowers accuracy, whereas together they bring the layer-wise attention close to that of the full model. Extensive experiments show that \method{} achieves the best average retention on LLaVA-1.5-7B and 13B at every budget and also improves AnchorPrune on Qwen2.5-VL-7B. Notably, with only 64 tokens, it retains 98.1\% of the performance of LLaVA-1.5-7B over nine benchmarks at a 1.97$\times$ speed-up, against 96.8\% for the strongest baseline.
\end{abstract}

\section{Introduction}
\label{sec:intro}

Multimodal large language models (MLLMs) such as LLaVA~\citep{liu2024llava15}, Qwen-VL~\citep{bai2023qwenvl,bai2025qwen25vl} and InternVL~\citep{chen2024internvl} have shown remarkable progress in visual understanding, but they incur substantial inference costs because each image is encoded into a long sequence of visual tokens. LLaVA-1.5 encodes a 336$\times$336 image into 576 tokens, LLaVA-NeXT~\citep{liu2024llavanext} scales to 2,880 tokens at higher resolution, and video models~\citep{lin2023videollava} require thousands more. These tokens far outnumber the text tokens, and since the cost of attention grows quadratically with sequence length~\citep{vaswani2017attention}, they dominate the cost of every forward pass and hinder deployment on resource-constrained platforms such as edge devices~\citep{ding2022offloading}. A natural approach to accelerate inference is therefore training-free visual token pruning, which discards most visual tokens before they enter the language model.

Existing pruning methods mainly differ in how they choose the tokens to keep: by the [CLS] attention of the vision encoder~\citep{zhang2024fastervlm,yang2025visionzip}, by coverage of the image~\citep{deng2025scope}, by relevance to the question~\citep{oh2026anchorprune}, or by the diversity of the kept set~\citep{alvar2025divprune,wen2025dart}, possibly conditioned on the instruction~\citep{zhang2025cdpruner}. Despite their differences, these methods share an implicit premise: once a good subset is selected, the language model can consume it as if it were the full sequence. In this paper, we show that this premise does not hold.

\begin{figure}[t]
  \centering
  \includegraphics[width=0.62\linewidth]{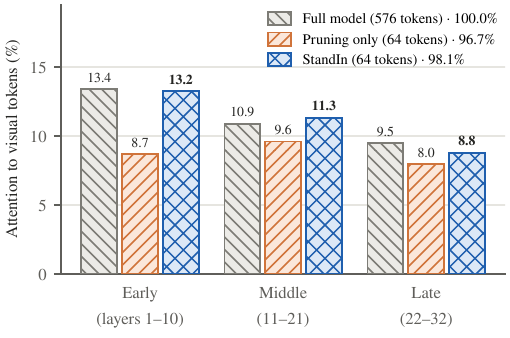}
  \caption{Pruning reduces the attention that the LLM pays to visual tokens, most strongly in early layers. Bars show the visual attention share of the last prompt token, averaged within each layer group (GQA, LLaVA-1.5-7B, 64 tokens); the legend gives the average retention over GQA, POPE, TextVQA and MME. By restoring original positions together with a mass-aware attention bias, \method{} brings the attention close to that of the full model and recovers accuracy.}
  \label{fig:teaser}
\end{figure}

Pruning changes not only which tokens the LLM sees, but also how it attends to them. As shown in Figure~\ref{fig:teaser}, the share of attention that LLaVA-1.5-7B places on visual tokens drops in every layer group after pruning, most strongly in the early layers. In the first two layers, the full model devotes 62\% and 33\% of its attention to vision; after a strong selector keeps 64 tokens, these shares fall to 26\% and 14\%. The cause lies in the softmax: the removed tokens take their share of the denominator with them, and nothing in the pruned sequence tells the model that each kept token now stands for many others. Because this loss comes from the removal itself rather than from which tokens are removed, better selection alone cannot undo it.

More specifically, pruning alters the input of the LLM in two ways beyond removing content. First, the kept tokens are re-indexed consecutively, which shifts them and all subsequent text tokens away from their positions in the full sequence. Second, the removed tokens leave the softmax, which shrinks the attention mass on vision. Each change admits a natural correction that has been used in isolation: keeping the original position ids preserves the layout of the image~\citep{chien2025gap}, and adding the logarithm of each kept token's mass, \emph{i.e.}, the number of tokens it represents, to its attention logit makes the softmax count it as that many tokens~\citep{bolya2023tome,wang2026era}. We find that the two corrections are tightly coupled. On LLaVA-1.5-7B with 64 tokens, original positions alone lower the average retention from 96.7\% to 93.5\%, because they restore the full distance between image and text while most of the tokens that shared the attention are gone. The mass bias alone slightly lowers it to 96.5\%, as it overshoots the full model in the middle layers while still falling short in the first two. Applied together, the two corrections bring the layer-wise attention closest to that of the full model and raise the retention to 98.1\%. These observations suggest that token pruning should not end with selection: each kept token should also take over both the position and the attention mass of the tokens it replaces.

Motivated by this, we propose \method{}, a training-free pruning method in which each kept token \emph{stands in} for the tokens it replaces: it stays at its original place in the image and inherits their share of attention. \method{} consists of three components. First, a coverage-based selector picks query-relevant anchors and then adds tokens by facility-location coverage, so that each kept token resembles the tokens it will represent. Second, each pruned token is assigned to its most similar kept token, the resulting masses are normalized to sum to the original number of visual tokens, and the kept tokens enter the LLM at their original positions with a bias proportional to their log mass added to their attention logits. Third, the strength of the bias is calibrated per layer group, without labels, by matching the full model's visual attention on 100 COCO images. Since \method{} keeps each token's own features and folds the bias into the queries and keys, it runs with fused attention kernels and adds only 2--7\,ms of latency over AnchorPrune, depending on the budget.

We evaluate \method{} on LLaVA-1.5-7B and 13B, Qwen2.5-VL-7B and LLaVA-NeXT-7B against VisionZip~\citep{yang2025visionzip}, SCOPE~\citep{deng2025scope}, AnchorPrune~\citep{oh2026anchorprune} and CDPruner~\citep{zhang2025cdpruner}. On LLaVA-1.5, \method{} achieves the best average retention at every budget, and its margin over the strongest baseline grows as the budget shrinks. Notably, with only 64 tokens, it retains 98.1\% of the performance of LLaVA-1.5-7B over nine benchmarks, against 96.8\% for the strongest baseline; with 128 tokens, it retains 99.0\% of the performance of LLaVA-1.5-13B, against 96.9\%. On Qwen2.5-VL-7B, its position and bias corrections act as a plug-in for AnchorPrune and improve its average retention at all three budgets.

In summary, our contributions are threefold:
\begin{itemize}
  \item We reveal that visual token pruning, beyond removing content, shifts the positions of the kept tokens and drains the attention that the LLM pays to vision. We further show that the two effects are coupled: original positions alone push the attention further from the full model, the mass bias alone overshoots it in the middle layers, and only their combination restores the layer-wise attention profile.
  \item We propose \method{}, a training-free pruning method that combines coverage-based selection with a mass-conserving attention bias at the original positions, whose strength is set by label-free calibration against the full model's attention.
  \item Extensive experiments on four MLLMs and up to nine benchmarks demonstrate that \method{} achieves the best average retention on LLaVA-1.5 at every budget, with only 2--7\,ms of overhead over AnchorPrune, and that its attention-side corrections transfer to AnchorPrune on Qwen2.5-VL.
\end{itemize}

\section{Related Work}
\label{sec:related}

\paragraph{Visual token pruning.}
Visual tokens can be compressed by learned modules~\citep{li2024llamavid}, but this requires training the MLLM, which is costly at scale~\citep{chen2019bpt}; we focus on training-free pruning. Training-free methods fall into two groups by where they act. The first prunes inside the LLM, ranking visual tokens by the text-to-image attention of an intermediate layer~\citep{chen2024fastv,xing2025pdrop,zhang2025sparsevlm}. The second prunes before the LLM, using only the vision encoder and the instruction. Within this group, FasterVLM~\citep{zhang2024fastervlm} keeps the tokens that receive the most [CLS] attention, and VisionZip~\citep{yang2025visionzip} additionally merges the rest into a few contextual tokens; SCOPE~\citep{deng2025scope} selects tokens that jointly cover the image and carry high saliency; AnchorPrune~\citep{oh2026anchorprune} first protects a set of query-relevant anchors and then expands it by importance-weighted novelty; and CDPruner~\citep{zhang2025cdpruner} maximizes the diversity of the kept tokens conditioned on the instruction. Similarity-based methods such as DivPrune~\citep{alvar2025divprune} and DART~\citep{wen2025dart} instead remove duplicated tokens to keep the retained set diverse. These methods differ in how they select tokens, but all of them pass the selected tokens to the LLM unchanged. \method{} belongs to the second group, and its selector builds on AnchorPrune and SCOPE. Its main difference lies after selection: it changes how the LLM attends to the tokens that remain.

\paragraph{Token merging and attention rectification.}
Instead of discarding tokens, token merging combines them. ToMe~\citep{bolya2023tome} merges similar tokens in vision transformers and introduces proportional attention, which adds the log of each merged token's size to its attention logit so that the softmax counts it as that many tokens. In MLLMs, LLaVA-PruMerge~\citep{shang2025prumerge} selects visual tokens by [CLS] attention and merges the pruned ones into them, and PACT~\citep{dhouib2025pact} prunes unimportant visual tokens and clusters redundant ones at an early layer of the LLM, applying proportional attention to the merged tokens. ERA~\citep{wang2026era} is the closest work to ours. It describes the distortion of attention after pruning as attention logit collapse, recycles pruned tokens into anchors by feature averaging, and injects the log of a saliency-weighted cluster size into the attention logits with a fixed weight, using a dimension-augmented implementation. \method{} shares the log-mass correction but differs from ERA in four ways: it keeps each token's own features, since merging brings no consistent gain in our ablation (Section~\ref{sec:ablation}); it normalizes the masses so that they sum to the original number of visual tokens; it sets the bias strength per layer group by label-free calibration against the full model's attention; and it shows how the correction interacts with position ids. We adopt ERA's augmented-dimension implementation for efficiency.

\paragraph{Position ids after pruning.}
Most pruning methods re-index the kept visual tokens consecutively. GAP~\citep{chien2025gap} traces the loss of visual grounding after pruning to this misalignment and restores the original position ids of the kept tokens; VPRune~\citep{lv2026vprune} and IVC-Prune~\citep{sun2026ivcprune} also keep original positions. PoRe~\citep{zhao2025pore} addresses a related positional effect at the selection stage, adjusting the text-to-image attention used to rank visual tokens to counter its recency bias. These works treat position ids on their own. We show that on LLaVA-1.5 original positions help only together with the mass bias, since alone they lower visual attention in every layer, and that multi-crop models are better served by compact positions (Section~\ref{sec:next}).

\section{Method}
\label{sec:method}

\begin{figure}[t]
  \centering
  \includegraphics[width=\linewidth]{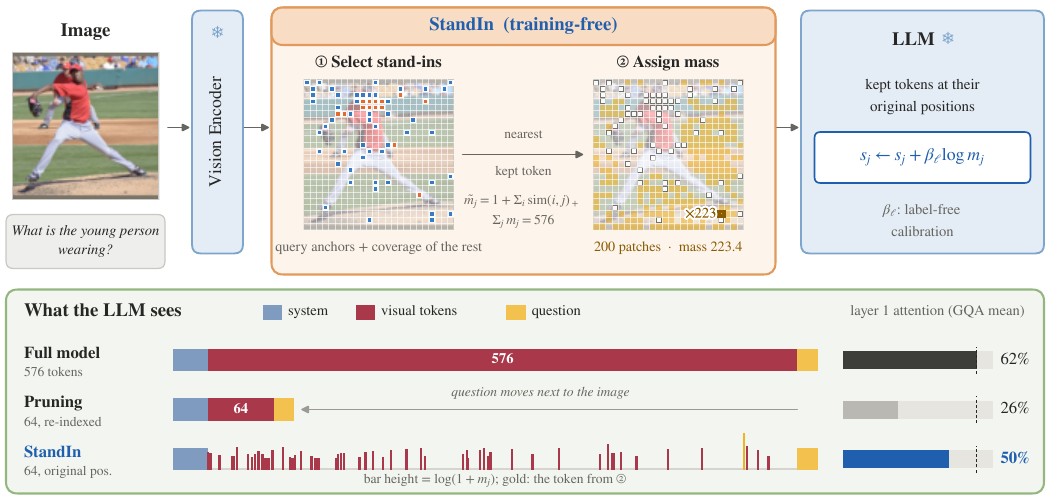}
\caption{Overview of \method{} (LLaVA-1.5-7B, 64 tokens, a GQA question). (1)~Stage~1 picks anchors relevant to the question (orange) and Stage~2 adds coverage tokens (blue) for the rest of the image. (2)~Each pruned token is assigned to its most similar kept token, whose mass $m_j$ counts the tokens it stands in for, with $[x]_+=\max(x,0)$; gold marks one kept token and the 200 patches it stands in for, which need not be contiguous. The LLM receives the kept tokens at their original positions and adds $\beta_\ell \log m_j$ to their attention logits, with $\beta_\ell$ calibrated without labels. Bottom: standard pruning re-indexes the kept tokens, and because the removed tokens no longer share the softmax, the layer-1 visual attention share falls from 62\% to 26\%; \method{} restores it to 50\%. Bar height is $\log(1+m_j)$; attention values are GQA averages. Snowflakes mark frozen modules.}
  \label{fig:method}
\end{figure}

\method{} prunes visual tokens before the LLM and then corrects how the LLM attends to the tokens that remain (Figure~\ref{fig:method}). We first formalize the two side effects of pruning (Section~\ref{sec:prelim}). We then present the coverage-based selector (Section~\ref{sec:select}), the mass-conserving attention bias (Section~\ref{sec:mass}), the original positions (Section~\ref{sec:pos}), the label-free calibration of the bias strength (Section~\ref{sec:calib}), and a fused implementation (Section~\ref{sec:impl}).

\subsection{Preliminaries}
\label{sec:prelim}

\paragraph{Visual token pruning.}
Given an image and a text instruction, an MLLM such as LLaVA encodes the image into $N$ visual tokens $\{v_i\}_{i=1}^{N}$ with a vision encoder, typically a ViT~\citep{dosovitskiy2021vit}, followed by a projector, and feeds the sequence [system prompt; visual tokens; text] to the language model, Vicuna~\citep{chiang2023vicuna} in the case of LLaVA-1.5. A training-free pruning method selects an index set $S\subseteq\{1,\dots,N\}$ with $|S|=K\ll N$ and passes only the kept tokens $\{v_j\}_{j\in S}$ to the LLM.

\paragraph{Visual attention share.}
In each attention head of the LLM, a query $q$ attends to the key $k_j$ with weight
\begin{equation}
  a_j=\frac{\exp(s_j)}{\sum_{t}\exp(s_t)},\qquad s_j=\frac{q^\top k_j}{\sqrt d},
  \label{eq:attn}
\end{equation}
where $t$ ranges over all keys visible to $q$, $d$ is the head dimension, and RoPE~\citep{su2024roformer} encodes the position of each token in $q$ and $k_j$. We call the total weight on the visual keys the \emph{visual attention share},
\begin{equation}
  \rho=\frac{Z_{\mathrm{vis}}}{Z_{\mathrm{vis}}+Z_{\mathrm{txt}}},\qquad Z_{\mathrm{vis}}=\sum_{j=1}^{N}\exp(s_j),
  \label{eq:share}
\end{equation}
where $Z_{\mathrm{txt}}$ is the corresponding sum over the system-prompt and text keys. We measure $\rho$ at the last prompt token and average it over heads.

\paragraph{Two side effects of pruning.}
Beyond removing content, pruning changes the input of the LLM in two ways. First, the kept tokens are usually re-indexed consecutively, so their position ids, and those of all text tokens after them, differ from those in the full sequence. Second, the removed tokens no longer contribute to the softmax denominator: pruning replaces $Z_{\mathrm{vis}}$ in Eq.~\eqref{eq:share} by $Z_S=\sum_{j\in S}\exp(s_j)<Z_{\mathrm{vis}}$. Since $\rho$ increases with $Z_{\mathrm{vis}}$, the visual attention share shrinks for fixed logits, no matter which tokens are kept. Section~\ref{sec:mass} restores the attention mass, Section~\ref{sec:pos} restores the positions, and Section~\ref{sec:calib} sets the strength of the correction.

\subsection{Coverage-based selection}
\label{sec:select}

We select tokens in two stages: first the anchors that the question needs, then the tokens that cover the rest of the image. Stage~1 follows AnchorPrune~\citep{oh2026anchorprune}. Each visual token $u$ receives a relevance score $r_u$, the sum of AnchorPrune's CLIP-based~\citep{radford2021clip} relevance score and the token's maximum similarity to the instruction's token embeddings in the LLM embedding space, each min-max normalized. The top-ranked tokens form an adaptive anchor set $A$, whose size is set by AnchorPrune's patience rule.

Stage~2 fills the remaining $K-|A|$ slots by weighted facility-location coverage. Let $h_u$ be the penultimate-layer feature of the vision encoder for token $u$, $\simf(u,v)$ the cosine similarity between $h_u$ and $h_v$, and $[x]_+=\max(x,0)$. Each token $u$ receives a weight $w_u=c_u(1+\lambda r_u)$, where $c_u\in(0,1]$ is its [CLS] attention divided by the maximum over all tokens, so that salient and relevant regions count more. The anchors provide a discounted initial coverage $\mathrm{cov}^0_u=\gamma\max_{a\in A}\simf(u,a)$, and the coverage achieved by a set $T$ of added tokens is
\begin{equation}
  F(T)=\sum_{u=1}^{N} w_u\,\max\Big(\{\mathrm{cov}^0_u\}\cup\{\simf(u,v)\}_{v\in T}\Big).
  \label{eq:fl}
\end{equation}
Starting from $T=\emptyset$ and $\mathrm{cov}_u=\mathrm{cov}^0_u$, we greedily add the token with the largest coverage gain until $|A\cup T|=K$:
\begin{align}
  v^\star &= \arg\max_{v\notin A\cup T}\ \sum_{u=1}^{N} w_u\big[\simf(u,v)-\mathrm{cov}_u\big]_+, \label{eq:greedy}\\
  \mathrm{cov}_u &\leftarrow \max\big(\mathrm{cov}_u,\simf(u,v^\star)\big),\qquad T\leftarrow T\cup\{v^\star\}, \nonumber
\end{align}
and keep $S=A\cup T$. The sum in Eq.~\eqref{eq:greedy} is exactly the marginal gain $F(T\cup\{v\})-F(T)$. Since all weights are non-negative, $F(T)-F(\emptyset)$ is a normalized monotone submodular function, so greedy selection attains the standard $(1-1/e)$ approximation~\citep{nemhauser1978submodular}. We use $\gamma=0.7$ and $\lambda=1$ throughout. Facility location favors tokens that are similar to many others, so each kept token resembles the tokens it will later represent, a property that the mass bias relies on (Section~\ref{sec:analysis}).

\subsection{Mass-conserving attention bias}
\label{sec:mass}

To restore the attention mass of the removed tokens, each kept token takes over the mass of the tokens it replaces. Each pruned token $i\notin S$ is assigned to its most similar kept token, $\pi(i)=\arg\max_{j\in S}\simf(i,j)$. The mass of a kept token counts itself and the pruned tokens assigned to it, weighted by similarity, and is normalized so that the total mass equals the original number of visual tokens $N$:
\begin{equation}
  \tilde m_j=1+\sum_{i\notin S:\,\pi(i)=j}\big[\simf(i,j)\big]_+,\qquad
  m_j=N\,\frac{\tilde m_j}{\sum_{j'\in S}\tilde m_{j'}}.
  \label{eq:mass}
\end{equation}
Since $[\simf(i,j)]_+\le 1$, we have $\sum_{j'\in S}\tilde m_{j'}\le K+(N-K)=N$, hence $m_j\ge\tilde m_j\ge 1$ and $\log m_j\ge 0$. In every layer $\ell$, the attention logit of each kept visual key is shifted by its log mass, while the text keys are unchanged:
\begin{equation}
  s_j\leftarrow\frac{q^\top k_j}{\sqrt d}+\beta_\ell\log m_j
  \quad\Longrightarrow\quad
  a_j\propto m_j^{\beta_\ell}\exp\!\Big(\frac{q^\top k_j}{\sqrt d}\Big).
  \label{eq:bias}
\end{equation}
With $\beta_\ell=1$, a kept token behaves in the softmax as $m_j$ identical copies of itself, and the visual part of the denominator becomes $\sum_{j\in S}m_j\exp(s_j)$. If every pruned token had a similarity of 1 to its representative and the same logit, then $m_j=1+|\{i:\pi(i)=j\}|$ and this sum would equal $Z_{\mathrm{vis}}$ in Eq.~\eqref{eq:share} exactly. The normalization keeps the total mass at $N$ for every budget $K$ and removes the need for a similarity threshold. The correction acts only on the attention logits: we do not merge features, and each kept token keeps its own representation.

\subsection{Original positions}
\label{sec:pos}

Each kept token $j\in S$ receives position $p_0+j-1$, where $p_0$ is the position of the first visual token, and the $t$-th token after the image receives position $p_0+N+t-1$, as in the full sequence; decoding continues from there. The pruned sequence therefore has gaps in its position ids but preserves the image layout and the distance between text and image. Restoring this distance alone, however, lowers the visual attention share further: the kept tokens are as far from the text as in the full sequence, but most of the tokens that shared the attention are gone. The mass bias compensates for this loss, which is why the two components are used together (Section~\ref{sec:ablation}).

\subsection{Label-free calibration}
\label{sec:calib}

The appropriate bias strength depends on the model, the budget and the position scheme (Appendix~\ref{app:beta}), so we set it by matching the full model's attention, which requires no labels. We split the 32 layers into three groups (layers 1--10, 11--21 and 22--32) and share one $\beta$ within each group. On 100 COCO train2017 images~\citep{lin2014coco} with the prompt ``Describe the image briefly.'', let $\bar\rho_g$ denote the visual attention share of Eq.~\eqref{eq:share} averaged over the layers of group $g$ and over the images. From early to late, each group takes the value that best matches the full model:
\begin{equation}
  \beta_g=\arg\min_{\beta\in\mathcal B}\big|\bar\rho_g(\beta)-\bar\rho^{\,\mathrm{full}}_g\big|,\qquad
  \mathcal B=\{0,0.25,0.5,0.75,1,1.25,1.5,2\},
  \label{eq:calib}
\end{equation}
where $\bar\rho_g(\beta)$ is measured on the pruned model with $\beta$ in group $g$ and the calibrated values in the earlier groups, and $\beta_\ell=\beta_g$ for every layer $\ell$ in group $g$. Calibration takes a few minutes per model and budget. The selected values are stable: 0.75 for all three groups on LLaVA-1.5-7B with 32 and 64 tokens, and $(0.75, 0.75, 1.0)$ with 128 and 192 tokens.

\subsection{Efficient implementation}
\label{sec:impl}

An explicit additive attention mask would rule out fused attention kernels~\citep{dao2022flashattention}. Following ERA~\citep{wang2026era}, we instead fold the bias into the queries and keys after RoPE. Each query is extended with a constant 1 and each visual key with its scaled log mass:
\begin{equation}
  \hat q=\begin{bmatrix}q\\1\end{bmatrix},\qquad
  \hat k_j=\begin{bmatrix}k_j\\\sqrt d\,\beta_\ell\log m_j\end{bmatrix},\qquad
  \frac{\hat q^\top\hat k_j}{\sqrt d}=\frac{q^\top k_j}{\sqrt d}+\beta_\ell\log m_j,
  \label{eq:fused}
\end{equation}
with the extra entry set to zero for text keys, so that the scaled dot product reproduces Eq.~\eqref{eq:bias} exactly. We pad the head dimension from $d=128$ to 136, a multiple of 8, pad the values with zeros, call scaled dot-product attention with the original scale $1/\sqrt{128}$, and drop the padded output dimensions. Augmented keys are written to the KV cache once at prefill, so each decoding step only augments the new token. Position ids are computed once per forward pass, and the RoPE tables are precomputed. With these changes, \method{} adds 2--7\,ms of end-to-end latency over AnchorPrune, depending on the budget (Section~\ref{sec:efficiency}).

\section{Experiments}
\label{sec:exp}

\subsection{Setup}
\label{sec:setup}

\paragraph{Models and benchmarks.}
We evaluate on LLaVA-1.5-7B and LLaVA-1.5-13B~\citep{liu2024llava15}, Qwen2.5-VL-7B~\citep{bai2025qwen25vl} and LLaVA-NeXT-7B~\citep{liu2024llavanext}. The main benchmarks are GQA~\citep{hudson2019gqa} (test-dev balanced, 12,578 questions), POPE~\citep{li2023pope} (8,910 questions, F1 averaged over the random, popular and adversarial splits), TextVQA~\citep{singh2019textvqa} (validation, 5,000 questions) and MME~\citep{fu2023mme} (perception score), evaluated with the official LLaVA scripts and greedy decoding. We further evaluate on MMBench~\citep{liu2024mmbench} (English and Chinese dev), ScienceQA-IMG~\citep{lu2022scienceqa}, SEED-Bench~\citep{li2024seedbench} (image) and VizWiz~\citep{gurari2018vizwiz} (validation) with lmms-eval~\citep{zhang2024lmmseval}. Avg.\ is the mean over benchmarks of each score divided by the full model's score.

\paragraph{Baselines.}
We compare with four recent training-free methods: VisionZip~\citep{yang2025visionzip}, SCOPE~\citep{deng2025scope}, AnchorPrune~\citep{oh2026anchorprune} and CDPruner~\citep{zhang2025cdpruner}, all run from their official code in the same pipeline. On LLaVA-1.5-13B we also include ERA~\citep{wang2026era} with the numbers reported in its paper, as its code is not released. Reproduction details are given in Appendix~\ref{app:impl}.

\paragraph{Implementation.}
We use $\gamma=0.7$ and $\lambda=1$ for all models and budgets, and calibrate $\beta$ as in Section~\ref{sec:calib}. Ablations and analyses are conducted on LLaVA-1.5-7B and report the average retention over the four main benchmarks, GQA, POPE, TextVQA and MME. All experiments run on a single NVIDIA A40.

\subsection{Main results}
\label{sec:main}

\begin{table}[t]
  \centering
  \caption{Results on LLaVA-1.5-7B. MME is the perception score; MMB and MMB$^{\mathrm{CN}}$ are the English and Chinese MMBench dev sets, SQA$^{\mathrm{I}}$ is ScienceQA-IMG and SEED$^{\mathrm{I}}$ is SEED-Bench (image). Avg.\ is the mean retention over all nine benchmarks relative to the full model. Best per budget in bold, second best in italics, ranked on unrounded scores.}
  \label{tab:main7b}
  \setlength{\tabcolsep}{4pt}
  \resizebox{\linewidth}{!}{%
  \begin{tabular}{lcccccccccc}
    \toprule
    Method & GQA & POPE & TextVQA & MME & MMB & MMB$^{\mathrm{CN}}$ & SQA$^{\mathrm{I}}$ & SEED$^{\mathrm{I}}$ & VizWiz & Avg.\ (\%) \\
    \midrule
    \multicolumn{11}{c}{\textbf{Upper bound: all 576 tokens}} \\
    \midrule
    LLaVA-1.5-7B & 61.9 & 85.9 & 58.3 & 1505.1 & 64.1 & 56.0 & 69.6 & 66.2 & 54.0 & 100.0 \\
    \midrule
    \budgetw{Retain 192 tokens}{66.7\%} \\
    \midrule
    VisionZip (CVPR'25) & 59.2 & 85.4 & 57.2 & 1441.8 & \second{63.7} & 54.0 & 68.5 & 63.3 & 53.9 & 97.6 \\
    SCOPE (NeurIPS'25) & 60.1 & 86.4 & \second{57.7} & \second{1466.6} & 63.5 & 54.0 & \best{69.0} & 64.2 & 54.2 & 98.4 \\
    AnchorPrune (ECCV'26) & \second{60.4} & \second{86.9} & 57.6 & 1458.4 & 63.6 & \second{54.5} & 68.4 & 64.4 & \second{54.3} & \second{98.5} \\
    CDPruner (NeurIPS'25) & 60.3 & \best{87.3} & 57.3 & 1447.3 & \best{64.3} & 53.3 & \second{68.7} & \second{64.8} & \best{54.3} & 98.4 \\
    \ours \textbf{\method{} (ours)} & \best{61.7} & 85.7 & \best{58.2} & \best{1493.3} & \best{64.3} & \best{54.7} & 68.4 & \best{65.9} & 52.9 & \best{99.1} \\
    \midrule
    \budgetw{Retain 128 tokens}{77.8\%} \\
    \midrule
    VisionZip (CVPR'25) & 57.7 & 83.2 & 56.8 & 1433.2 & 62.3 & 53.4 & \second{68.7} & 61.4 & 54.2 & 96.3 \\
    SCOPE (NeurIPS'25) & 59.6 & 85.9 & \second{57.2} & 1441.6 & 62.4 & \second{53.9} & 68.4 & 62.9 & 54.7 & 97.6 \\
    AnchorPrune (ECCV'26) & \second{59.8} & \second{86.9} & 57.0 & \second{1445.4} & \second{63.1} & 53.4 & \best{68.7} & 63.7 & \second{54.8} & \second{98.0} \\
    CDPruner (NeurIPS'25) & 59.8 & \best{87.6} & 56.2 & 1437.2 & 62.5 & 51.9 & \best{68.7} & \second{64.1} & \best{55.8} & 97.7 \\
    \ours \textbf{\method{} (ours)} & \best{61.5} & 85.8 & \best{57.6} & \best{1478.7} & \best{64.3} & \best{54.5} & 68.4 & \best{65.8} & 52.7 & \best{98.8} \\
    \midrule
    \budgetw{Retain 64 tokens}{88.9\%} \\
    \midrule
    VisionZip (CVPR'25) & 55.1 & 77.0 & 55.5 & 1363.3 & 60.1 & 51.5 & \second{68.9} & 57.9 & 54.7 & 93.1 \\
    SCOPE (NeurIPS'25) & 58.3 & 84.1 & \best{56.6} & 1398.0 & \second{61.5} & 52.1 & 68.6 & 61.5 & \second{56.5} & 96.4 \\
    AnchorPrune (ECCV'26) & 58.6 & 85.9 & 56.2 & \second{1423.8} & 61.1 & \second{52.3} & \best{68.9} & 61.9 & 56.2 & \second{96.8} \\
    CDPruner (NeurIPS'25) & \second{58.6} & \best{87.5} & 55.1 & 1403.4 & 60.9 & 50.1 & 68.2 & \second{62.6} & \best{56.7} & 96.3 \\
    \ours \textbf{\method{} (ours)} & \best{60.5} & \second{85.9} & \second{56.6} & \best{1467.6} & \best{64.8} & \best{54.0} & 68.2 & \best{65.1} & 52.3 & \best{98.1} \\
    \midrule
    \budgetw{Retain 32 tokens}{94.4\%} \\
    \midrule
    SCOPE (NeurIPS'25) & 56.3 & 80.5 & \best{54.6} & 1371.9 & \second{60.6} & \second{50.1} & \second{69.5} & 59.2 & \best{56.9} & 94.2 \\
    AnchorPrune (ECCV'26) & 56.9 & \second{85.4} & \second{54.2} & \second{1388.0} & 60.1 & 49.8 & \best{69.5} & 59.8 & \second{56.3} & \second{94.9} \\
    CDPruner (NeurIPS'25) & \second{56.9} & \best{87.8} & 53.2 & 1382.8 & 59.9 & 46.5 & 69.2 & \second{61.0} & 56.2 & 94.4 \\
    \ours \textbf{\method{} (ours)} & \best{58.8} & 85.4 & 54.0 & \best{1469.0} & \best{64.0} & \best{50.9} & 67.7 & \best{63.4} & 52.7 & \best{96.2} \\
    \bottomrule
  \end{tabular}}
\end{table}

\begin{figure}[t]
  \centering
  \includegraphics[width=\linewidth]{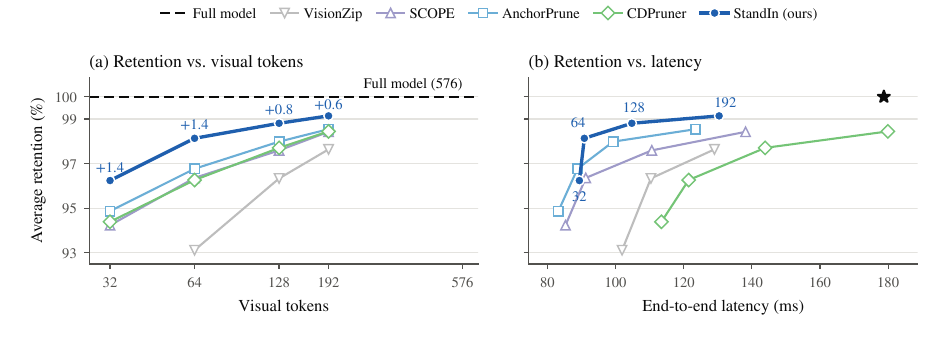}
  \caption{Average retention over the nine benchmarks on LLaVA-1.5-7B against (a)~the number of visual tokens and (b)~end-to-end latency. \method{} leads the strongest baseline by 1.37, 1.37, 0.82 and 0.60 percentage points with 32, 64, 128 and 192 tokens, respectively. Latency is the mean over 100 POPE images on one A40 at batch size 1, after five warm-up images.}
  \label{fig:pareto}
\end{figure}

\paragraph{LLaVA-1.5-7B.}
As shown in Table~\ref{tab:main7b}, \method{} achieves the highest average retention over the nine benchmarks at every budget, from 96.2\% with 32 tokens to 99.1\% with 192 tokens. Its margin over the strongest baseline grows as the budget shrinks, from 0.6 points with 192 tokens to 1.4 points with 64 and 32 tokens (Figure~\ref{fig:pareto}a). On the four main benchmarks, the gains come mainly from GQA, where \method{} leads the best baseline by 1.3 to 1.9 points, and from MME, where it leads by 27 to 81 points. On TextVQA, it is best with 128 and 192 tokens, ties SCOPE with 64 tokens and trails it by 0.6 points with 32 tokens. CDPruner obtains the highest POPE score at every budget, even above the full model, by answering ``yes'' more often, which raises recall at the cost of precision (Appendix~\ref{app:popesplit}); \method{} stays within 0.5 points of the full model on POPE at all budgets.

\paragraph{Additional benchmarks.}
Averaged over the remaining five benchmarks, \method{} is also best at every budget: 98.8, 98.6, 98.2 and 96.3\% with 192, 128, 64 and 32 tokens, against at most 98.5, 98.1, 97.1 and 95.7\% for the baselines. It is best on MMBench, MMBench-CN and SEED at every budget, tying CDPruner on MMBench with 192 tokens, and its lead is largest with 64 and 32 tokens: 3.3 and 3.4 points on MMBench and 2.5 and 2.4 points on SEED. On ScienceQA, all methods are within 2 points of the full model, and \method{} trails the best baseline by up to 1.8 points. VizWiz is the exception: the baselines score up to 5.5\% above the full model, whereas \method{} stays 2 to 3\% below it.

\begin{table}[t]
  \centering
  \caption{Results on LLaVA-1.5-13B on the four main benchmarks. Best per budget in bold, second best in italics. $^\dagger$Numbers reported in the ERA paper; Avg.\ is computed against the full-model scores reported there.}
  \label{tab:main13b}
  \small
  \begin{tabular}{lccccc}
    \toprule
    Method & GQA & POPE & TextVQA & MME & Avg.\ (\%) \\
    \midrule
    \multicolumn{6}{c}{\textbf{Upper bound: all 576 tokens}} \\
    \midrule
    LLaVA-1.5-13B & 63.2 & 86.0 & 61.2 & 1529.9 & 100.0 \\
    \midrule
    \budget{Retain 128 tokens}{77.8\%} \\
    \midrule
    SCOPE (NeurIPS'25)            & 59.3 & 86.1 & 58.8 & 1444.4 & 96.1 \\
    AnchorPrune (ECCV'26)         & 59.7 & 86.5 & \second{58.9} & 1464.2 & 96.7 \\
    CDPruner (NeurIPS'25)         & \second{59.7} & \best{87.3} & 58.4 & \second{1473.3} & \second{96.9} \\
    ERA$^\dagger$ (arXiv'26)      & 59.5 & 86.9 & 58.2 & 1467.1 & 96.5 \\
    \ours \textbf{\method{} (ours)} & \best{62.4} & \second{86.9} & \best{60.2} & \best{1495.6} & \best{99.0} \\
    \midrule
    \budget{Retain 64 tokens}{88.9\%} \\
    \midrule
    SCOPE (NeurIPS'25)            & 58.7 & 83.1 & 58.1 & \second{1455.8} & 94.9 \\
    AnchorPrune (ECCV'26)         & 58.5 & 85.7 & \best{58.4} & 1430.0 & 95.2 \\
    CDPruner (NeurIPS'25)         & \second{59.4} & \best{87.1} & 57.5 & 1450.2 & \second{96.0} \\
    ERA$^\dagger$ (arXiv'26)      & 58.8 & 85.5 & 57.7 & 1446.2 & 95.3 \\
    \ours \textbf{\method{} (ours)} & \best{61.4} & \second{86.9} & \second{58.3} & \best{1462.5} & \best{97.2} \\
    \bottomrule
  \end{tabular}
\end{table}

\paragraph{LLaVA-1.5-13B.}
\method{} again leads at both budgets, retaining 97.2\% with 64 tokens and 99.0\% with 128 tokens, against 96.0\% and 96.9\% for CDPruner, the strongest baseline, and 95.3\% and 96.5\% for ERA (Table~\ref{tab:main13b}). The GQA margin widens to 2.0 and 2.7 points. With 128 tokens, \method{} is best on GQA, TextVQA and MME, and 0.4 points behind CDPruner on POPE.

\subsection{Other architectures}
\label{sec:arch}

\subsubsection{Qwen2.5-VL}
\label{sec:qwen}

\begin{table}[t]
  \centering
  \caption{Results on Qwen2.5-VL-7B (1,296 visual tokens), in AnchorPrune's evaluation setting. AnchorPrune + \method{} applies \method{}'s attention-side corrections, native M-RoPE positions and the conserved mass bias with calibrated $\beta$, to AnchorPrune's selector, whose official code numbers the kept tokens consecutively. \method{} (own selector) applies the same corrections to our selector with uniform coverage weights, since Qwen2.5-VL has no [CLS] token. Avg.\ is the mean retention over the seven benchmarks relative to the full model in our pipeline. Best per budget in bold.}
  \label{tab:qwen}
  \resizebox{\linewidth}{!}{%
  \begin{tabular}{lcccccccc}
    \toprule
    Method & MME & TextVQA & DocVQA & AI2D & MMMU & MMB$^{\mathrm{EN}}$ & MMB$^{\mathrm{CN}}$ & Avg.\ (\%) \\
    \midrule
    Qwen2.5-VL-7B (1,296 tokens) & 1688.53 & 82.73 & 94.17 & 83.84 & 50.44 & 83.85 & 80.33 & 100.00 \\
    \midrule
    \multicolumn{9}{c}{\textbf{Retain 256 tokens}~($\downarrow$80.2\%)} \\
    \midrule
    AnchorPrune (ECCV'26) & 1659.27 & 76.36 & 72.84 & 78.59 & 49.00 & 81.10 & 78.01 & 93.23 \\
    \ours \textbf{AnchorPrune + \method{}} & 1657.80 & \best{78.39} & \best{75.31} & 81.83 & \best{49.44} & 82.13 & \best{78.95} & \best{94.97} \\
    \method{} (own selector) & \best{1670.45} & 76.78 & 68.22 & \best{81.99} & 47.89 & \best{82.90} & 78.78 & 93.41 \\
    \midrule
    \multicolumn{9}{c}{\textbf{Retain 128 tokens}~($\downarrow$90.1\%)} \\
    \midrule
    AnchorPrune (ECCV'26) & \best{1662.53} & 68.46 & 50.94 & 77.49 & 46.11 & 79.55 & 75.43 & 86.85 \\
    \ours \textbf{AnchorPrune + \method{}} & 1639.75 & \best{70.08} & \best{51.45} & \best{79.73} & \best{47.67} & 80.93 & \best{77.84} & \best{88.49} \\
    \method{} (own selector) & 1645.07 & 66.72 & 45.06 & 78.40 & 45.78 & \best{81.01} & 76.98 & 86.09 \\
    \midrule
    \multicolumn{9}{c}{\textbf{Retain 64 tokens}~($\downarrow$95.1\%)} \\
    \midrule
    AnchorPrune (ECCV'26) & 1557.92 & \best{57.28} & \best{31.13} & 74.16 & \best{45.89} & 75.60 & 73.11 & 79.31 \\
    \ours \textbf{AnchorPrune + \method{}} & \best{1566.30} & 57.27 & 29.95 & \best{74.61} & 45.56 & \best{78.09} & \best{74.31} & \best{79.82} \\
    \method{} (own selector) & 1554.03 & 49.29 & 25.12 & 71.86 & 45.00 & 76.29 & 73.80 & 76.58 \\
    \bottomrule
  \end{tabular}}
\end{table}

Qwen2.5-VL-7B~\citep{bai2025qwen25vl} differs from LLaVA in two ways that matter for \method{}: its vision encoder has no [CLS] token, and its multimodal rotary embeddings (M-RoPE) give each visual token a position made of its row and column. We follow AnchorPrune's evaluation setting, in which 1008$\times$1008 inputs give 1,296 visual tokens, and use the seven benchmarks of its Qwen2.5-VL table. AnchorPrune's official code numbers the kept visual tokens consecutively and gives all three M-RoPE axes the same index. We add \method{}'s two attention-side changes to AnchorPrune's selector (AnchorPrune + \method{} in Table~\ref{tab:qwen}): the kept tokens keep their native M-RoPE positions and receive the conserved mass bias, with $\beta$ calibrated on the same 100 COCO images for three groups of Qwen's 28 layers. We also evaluate \method{} with its own selector, which uses AnchorPrune's anchors and uniform coverage weights in place of [CLS] attention.

The two changes raise AnchorPrune's average retention at every budget, by 0.5, 1.6 and 1.7 points with 64, 128 and 256 tokens (Table~\ref{tab:qwen}), and calibration selects the same $\beta$, $(0.75, 1.0, 1.25)$, at all three budgets. With 128 and 256 tokens the gains are spread over most benchmarks, for example 2.2 and 3.2 points on AI2D, while MME perception decreases by 22.8 points with 128 tokens. \method{} with its own selector, in contrast, trails AnchorPrune by 2.7 points with 64 tokens, mostly on TextVQA and DocVQA. On Qwen2.5-VL, the attention-side corrections of \method{} thus work as a plug-in for an existing selector, whereas our selector depends on the [CLS] attention that this model lacks.

\subsubsection{Multi-crop models: LLaVA-NeXT}
\label{sec:next}

\begin{table}[t]
  \centering
  \caption{Results on LLaVA-NeXT-7B (up to 2,880 visual tokens). All methods split the budget equally across the global view and the high-resolution crops and drop the newline tokens. Both baselines are our adaptations of the official selectors (Appendix~\ref{app:impl}). Best per budget in bold, second best in italics.}
  \label{tab:next}
  \small
  \begin{tabular}{llccccc}
    \toprule
    Tokens & Method & GQA & POPE & TextVQA & MME & Avg.\ (\%) \\
    \midrule
    Full & Full model & 64.3 & 86.5 & 61.3 & 1519.8 & 100.0 \\
    \midrule
    \multirow{3}{*}{320}
      & AnchorPrune* & \best{61.1} & \best{86.4} & \second{58.4} & \best{1497.7} & \best{97.2} \\
      & SCOPE        & \second{60.9} & 85.5 & \best{58.5} & \second{1472.1} & \second{96.5} \\
      & \method{}    & 59.8 & \second{86.3} & 56.3 & 1402.4 & 94.3 \\
    \midrule
    \multirow{3}{*}{160}
      & AnchorPrune* & \best{60.0} & \second{86.0} & \second{56.4} & \best{1463.4} & \best{95.3} \\
      & SCOPE        & \best{60.0} & 81.8 & \best{57.2} & \second{1446.5} & \second{94.1} \\
      & \method{}    & 59.2 & \best{86.8} & 52.5 & 1445.0 & 93.3 \\
    \bottomrule
  \end{tabular}
\end{table}

LLaVA-NeXT encodes a high-resolution image as a global view and several crops, with up to 2,880 visual tokens. Here \method{} trails the adapted AnchorPrune by 2.9 points with 320 tokens and 2.0 points with 160 tokens, while it obtains the best POPE score with 160 tokens (Table~\ref{tab:next}). An analysis on 1,000 GQA and 1,000 TextVQA questions with 160 tokens (Appendix~\ref{app:next}) traces the gap to two sources.

\paragraph{Original positions.}
LLaVA-NeXT places the global view and the crops in one visual sequence of about 2,100 tokens. Keeping 160 of them at their original positions, without the mass bias, makes the model collapse: GQA drops from 58.4 to 22.3 and TextVQA from 52.9 to 29.6, and many answers ignore the instruction or the question. The visual attention share falls by about half on the global view and by a third on the crops (Table~\ref{tab:nextattn}). On LLaVA-1.5, the same change also lowers the share (Figure~\ref{fig:coupling}) but costs only 3.9 GQA points even with 32 tokens (57.1 to 53.2), so the collapse is specific to the long multi-view sequence. The calibrated mass bias prevents it, bringing GQA back to 58.8, on par with AnchorPrune* (58.7). Original positions nevertheless still disturb the answer format: with 320 tokens, 53 MME answers are neither yes nor no, against 13 for AnchorPrune*. With compact positions, or with original positions on the global view and compact positions on the crops, such answers drop to 7--9 (Table~\ref{tab:nextpos}).

\paragraph{Selection.}
The remaining gap lies mostly on TextVQA and comes from the selector. With compact positions and no bias, our selector already scores 1.9 points below AnchorPrune* on TextVQA. Applied per view with about 32 tokens each, coverage-based selection spreads the budget over the view and drops fine text that novelty-based selection keeps. With compact or per-view positions, our selector stays 0.7 to 2.2 points behind AnchorPrune* on TextVQA.

\paragraph{What carries over.}
The calibrated mass bias transfers. Added with compact positions to AnchorPrune*'s selector, it gives 59.3 on GQA, 54.1 on TextVQA and 1465.7 on MME perception, against 58.7, 54.8 and 1463.4 without it. Calibration is essential here: a fixed $\beta=1$ costs 40 MME points, whereas calibration selects $(0.5, 0.25, 0)$, close to its choice for compact positions on LLaVA-1.5. On multi-crop models, compact positions with the calibrated bias are therefore the appropriate configuration, and the remaining gap is one of selection.

\subsection{Ablation study}
\label{sec:ablation}

\begin{table}[t]
  \centering
  \caption{Ablations on LLaVA-1.5-7B, average retention (\%) over the four main benchmarks. ``Calibrated'' uses the label-free $\beta$ of Section~\ref{sec:calib}. All rows use an anchor minimum of 5.}
  \label{tab:ablation}
  \small
  \begin{tabular}{lllcc}
    \toprule
    Variant & Positions & Mass bias & $K{=}64$ & $K{=}32$ \\
    \midrule
    Selector only                          & compact  & none                  & 96.66 & 94.87 \\
    + original positions                   & original & none                  & 93.54 & 87.35 \\
    + mass bias                            & compact  & conserved, calibrated & 96.48 & 93.82 \\
    + both (\method{})                     & original & conserved, calibrated & \best{98.08} & \best{96.17} \\
    \midrule
    Interpolated positions ($\alpha=0.5$)  & halfway  & conserved, calibrated & 97.97 & 95.58 \\
    Similarity mass with threshold, $\beta=1$ & original & similarity, fixed  & \best{98.08} & 94.24 \\
    + feature merging                      & original & similarity, fixed     & 97.93 & 94.64 \\
    \bottomrule
  \end{tabular}
\end{table}

\paragraph{Positions and mass interact.}
The first four rows of Table~\ref{tab:ablation} form a $2\times2$ ablation. With 64 tokens, original positions alone lower retention by 3.1 points and the mass bias alone by 0.2 points, whereas together they raise it by 1.4 points over the selector alone. With 32 tokens the interaction is stronger: $-7.5$, $-1.1$ and $+1.3$ points. Without the bias, original positions hurt MME the most, where the perception score drops from 1402.0 to 1123.7 with 32 tokens. With the mass bias, positions interpolated halfway between compact and original fall between the two, closer to original positions.

\paragraph{Mass definition and calibration.}
A similarity-weighted mass with a similarity threshold of 0.8 and a fixed $\beta=1$ matches the conserved mass with calibrated $\beta$ with 64 tokens (98.08 for both) but is 1.9 points worse with 32 tokens. At the tighter budget each kept token represents more pruned tokens, and the thresholded mass under-compensates. The conserved mass removes the threshold, and calibration removes the choice of $\beta$, which matters: with the similarity mass, accuracy is flat for $\beta$ between 0.75 and 1.25 but drops by about 2 points at $\beta=1.5$ (Appendix~\ref{app:sens}).

\paragraph{Feature merging.}
Averaging pruned features into their representatives, as in token merging and ERA, changes retention by $-0.15$ points with 64 tokens and $+0.40$ points with 32 tokens. Since it brings no consistent gain, \method{} keeps each token's own features and corrects only the attention.

\subsection{Analysis}
\label{sec:analysis}

\begin{figure}[t]
  \centering
  \includegraphics[width=\linewidth]{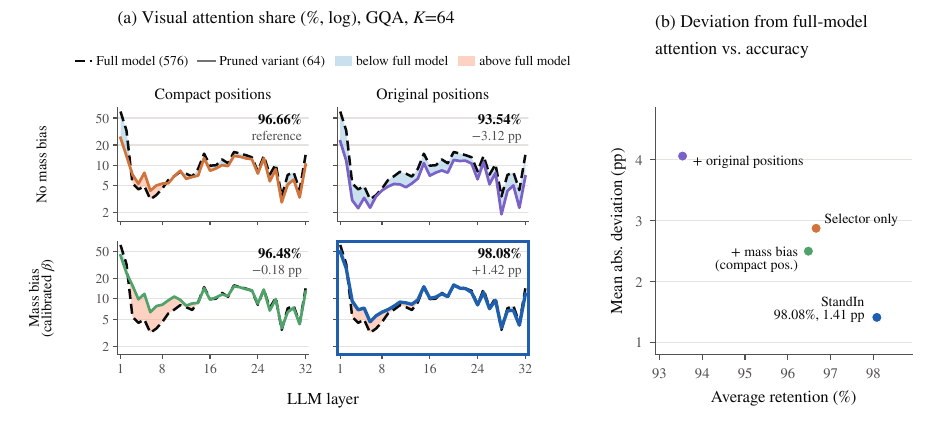}
  \caption{Visual attention share of the last prompt token in each layer (LLaVA-1.5-7B, 64 tokens, 200 questions). (a)~The $2\times2$ ablation on GQA: columns use compact or original positions, and rows use no bias or the calibrated mass bias. Blue and salmon areas mark attention below and above the full model, and each cell reports its average retention over the four main benchmarks. Neither correction alone restores the full-model profile; their combination comes closest. (b)~Mean absolute deviation from the full model over the 32 layers, averaged over GQA and POPE, against average retention.}
  \label{fig:coupling}
\end{figure}

\paragraph{Attention after pruning.}
We measure, for 200 questions each from POPE and GQA, the share of attention that the last prompt token places on visual tokens in each of the 32 layers (Figure~\ref{fig:coupling}). The four variants in Figure~\ref{fig:coupling}a form the $2\times2$ ablation of Table~\ref{tab:ablation}, with compact or original positions in the columns and no or calibrated mass bias in the rows. Averaged over layers and both benchmarks, \method{} deviates from the full model by 1.4 percentage points, against 2.5 for the mass bias alone, 2.9 for the selector alone and 4.1 for original positions alone. The difference is largest in the first two layers, where the full model places 62\% and 33\% of its attention on vision (GQA). The selector alone reaches 26\% and 14\%, original positions alone 23\% and 12\%, the mass bias alone 44\% and 24\%, and \method{} 50\% and 28\%. Original positions alone lower the share in all 32 layers, while the mass bias alone overshoots from layer 3 to layer 13. Attention and accuracy agree at the extremes: the variant closest to the full model is the most accurate, and the farthest is the least accurate (Figure~\ref{fig:coupling}b).

\paragraph{Bias and selector.}
The mass bias treats a kept token as copies of the tokens it represents, which is reasonable only if those tokens resemble it. With our selector, the mean cosine distance between a pruned token and its representative is 0.21; with AnchorPrune's selector, whose novelty-driven expansion favors outlying tokens, it is 0.42 (GQA, 200 questions, 64 tokens). The mass distribution itself is not more balanced under our selector (Gini coefficient 0.60 vs.\ 0.57), so the difference lies in how well each kept token represents its cluster. Consistent with this, adding the bias and original positions to AnchorPrune's selector lowers its retention on the four main benchmarks from 96.4\% to 95.7\%, whereas adding them to SCOPE's coverage-based selector raises it from 95.5\% to 97.0\% (similarity mass, $\beta=1$). With the conserved mass and calibrated $\beta$, the same changes do improve AnchorPrune's selector on Qwen2.5-VL (Section~\ref{sec:qwen}).

\begin{figure}[t]
  \centering
  \includegraphics[width=\linewidth]{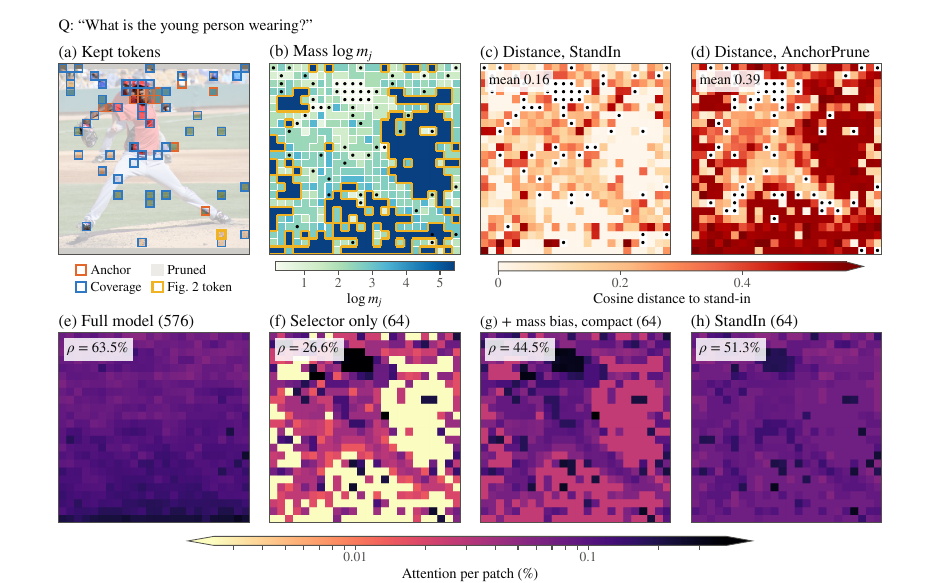}
  \caption{\method{} on a GQA question with 64 visual tokens. (a)~Kept tokens. (b)~Conserved mass, painted over the cluster of each kept token; the gold token, also marked in Figure~\ref{fig:method}, covers 200 patches with mass 223.4. (c,d)~Cosine distance from each pruned patch to its representative, with a mean of 0.16 for \method{} and 0.39 for AnchorPrune's selector. In (b)--(d), black dots mark the kept tokens of the respective selector. (e--h)~Layer-1 attention of the last prompt token, averaged over heads; each kept key's weight is spread uniformly over its cluster for display. The visual attention share $\rho$ is 63.5\%, 26.6\%, 44.5\% and 51.3\%, respectively.}
  \label{fig:mechanism}
\end{figure}

\paragraph{A single example.}
Figure~\ref{fig:mechanism} follows one GQA question through the method. The kept tokens are anchors and coverage tokens (a), and each of them stands in for a cluster of pruned patches whose size sets its mass (b); the gold token, the one marked in Figure~\ref{fig:method}, covers 200 patches with mass 223.4. Pruned patches lie close to their representative under our selector and far from it under AnchorPrune's, with mean cosine distances of 0.16 and 0.39 (c,d), the same pattern as the averages above. The layer-1 attention maps (e--h) show what this means for attention: the full model places 63.5\% of the last prompt token's attention on visual tokens, the selector alone 26.6\%, the mass bias with compact positions 44.5\% and \method{} 51.3\%.

\subsection{Efficiency}
\label{sec:efficiency}

\begin{table}[t]
  \centering
  \caption{Latency and memory on LLaVA-1.5-7B with 64 tokens: POPE, batch size 1, single A40, mean of 100 images after 5 warm-up images.}
  \label{tab:latency}
  \small
  \begin{tabular}{lccc}
    \toprule
    Method & End-to-end (ms) & Speed-up & Peak memory (MiB) \\
    \midrule
    Full model (576 tokens) & 178.8 & 1.00$\times$ & 14,847 \\
    AnchorPrune             & 88.8  & 2.01$\times$ & 14,329 \\
    CDPruner                & 121.5 & 1.47$\times$ & 15,024 \\
    \method{}               & 90.8  & 1.97$\times$ & 14,341 \\
    \bottomrule
  \end{tabular}
\end{table}

\method{} runs 1.97$\times$ faster than the full model and only 2.0\,ms slower than AnchorPrune, with nearly the same peak memory (Table~\ref{tab:latency}). In a per-stage timing run, selection, mass assignment and sequence preparation take 13.7\,ms against 12.5\,ms for AnchorPrune, and the LLM prefill and each decoding step take 1.1\,ms and 0.3\,ms longer. CDPruner spends 58.7\,ms in its vision and selection stages, against 24.5\,ms for \method{}. The fused implementation of Section~\ref{sec:impl} is essential: with an explicit mask and per-layer position handling, the end-to-end time of \method{} rises to 118.6\,ms.

Figure~\ref{fig:pareto} relates the accuracy of Section~\ref{sec:main} to this cost at all four budgets. With 64 tokens, \method{} retains slightly more than AnchorPrune does with 128 tokens (98.1\% against 98.0\%) at lower latency, and with 128 tokens it retains more than AnchorPrune does with 192 tokens (98.8\% against 98.5\%), again at lower latency (Figure~\ref{fig:pareto}b). At the other budgets the gap to AnchorPrune at equal token count is larger, about 5 to 7\,ms.

\section{Conclusion}
\label{sec:conclusion}

In this paper, we have shown that visual token pruning changes not only which tokens a multimodal LLM sees but also how it attends to them: the kept tokens are shifted from their original positions, and the attention that the LLM pays to vision drops sharply, most of all in the first layers. Restoring the original position ids and adding a mass-aware attention bias, each of which lowers accuracy alone, together bring the layer-wise attention close to that of the full model. Building on this finding, we have proposed \method{}, which combines coverage-based selection, a mass-conserving bias at the original positions and a label-free calibration of its strength. \method{} achieves the best average retention on LLaVA-1.5-7B and 13B at every budget, retaining 98.1\% of the full 7B model's performance over nine benchmarks with 64 tokens at an overhead of about 2\,ms over AnchorPrune, and its attention-side corrections also improve AnchorPrune on Qwen2.5-VL. These results establish restoring position and attention mass as an effective complement to token selection in training-free pruning.

\paragraph{Limitations and future work.}
On the multi-crop LLaVA-NeXT, original positions disrupt instruction following and our coverage-based selector drops fine text, so \method{} trails AnchorPrune; compact positions with the calibrated bias are the better configuration there. Our selector also relies on [CLS] attention, which models such as Qwen2.5-VL lack. Restoring positions in multi-view sequences and making coverage-based selection aware of fine text are natural directions for future work.

\bibliographystyle{plainnat}
\bibliography{references}

\clearpage
\appendix

\section{Implementation details}
\label{app:impl}

\paragraph{Selection.}
Stage~1 uses AnchorPrune's adaptive anchor procedure, which stops after three novelty events and keeps at most $K/2$ anchors; we set the minimum number of anchors to 5, while the original AnchorPrune uses 10 with 64 tokens. Stage~2 uses $\gamma=0.7$ and $\lambda=1$. Token importance $c_u$ is the [CLS] attention of the vision encoder's penultimate layer, averaged over heads and divided by its maximum over tokens. Similarities are cosine similarities between penultimate-layer features. The same settings are used for every model and budget.

\paragraph{Mass and bias.}
Pruned tokens are assigned with the same features and similarity. The bias is added to the attention logits of the kept visual keys in all 32 layers and all heads, during both prefill and decoding; text keys and the system prompt are unchanged.

\paragraph{Calibration.}
We draw 100 images from COCO train2017 with a fixed seed, excluding images that appear in any evaluation set. The prompt is ``Describe the image briefly.'' in the model's conversation template. The visual attention share is measured at the last prompt token in a single forward pass, averaged over heads, layers within a group and images. Groups are calibrated in the order early, middle, late, each with the earlier groups fixed.

\paragraph{Evaluation.}
We use the official LLaVA evaluation prompts, the vicuna\_v1 conversation template and greedy decoding, with seed 20261028. TextVQA prompts include the reference OCR tokens, as in the official LLaVA evaluation. POPE reports the F1 score averaged over its random, popular and adversarial splits (8,910 questions in total). The five additional benchmarks are evaluated with lmms-eval (commit d20cee9, batch size 1): MMBench English and Chinese dev, scored locally by option matching, ScienceQA-IMG, SEED-Bench image and VizWiz validation. Software: PyTorch 2.1.2 with CUDA 12.1 and Transformers 4.37.2, in float16, on one NVIDIA A40 (48\,GB).

\paragraph{Baselines.}
VisionZip uses 54/10, 108/20 and 162/30 dominant/contextual tokens for 64, 128 and 192 tokens. CDPruner uses its official release 1.0.0 with \texttt{visual\_token\_num} $=K$. Its evaluation loader reads each image on a new CUDA stream before the asynchronous copy to the GPU has finished; we add the missing synchronization (\texttt{wait\_stream}), which makes its answers deterministic and raises its POPE F1 with 64 tokens from 86.6 to 87.5, matching the paper. AnchorPrune uses the official code (commit 0e0098b); for 13B we apply its selector with the 7B settings. SCOPE uses its official default configuration. All baselines run in the same evaluation pipeline as \method{}.

\paragraph{Qwen2.5-VL.}
MMBench is scored locally by option matching. Our AnchorPrune runs match its paper within 0.7 points on every benchmark except TextVQA, and within 5.3 points on MME, at all three budgets. On TextVQA the full model already scores 82.7 in our pipeline against the 77.3 reported; all methods use the same pipeline.

\paragraph{LLaVA-NeXT.}
Every method splits the budget equally across the global view and the high-resolution crops and selects within each view. Newline tokens are dropped, are not counted in the budget and do not take part in the mass assignment. AnchorPrune* and SCOPE apply the official selection functions within each view; neither provides an official LLaVA-NeXT pipeline for this setting. AnchorPrune reports higher LLaVA-NeXT-7B scores (GQA 62.6 and TextVQA 60.1 with 160 tokens) with full-model scores close to ours (64.2 and 61.3), and its released code does not include LLaVA-NeXT. Re-implementing its cross-view budget allocation in our pipeline gives 59.7 and 56.5 with 160 tokens, close to AnchorPrune* (60.0 and 56.4), so we report all LLaVA-NeXT methods in the same pipeline.

\section{Calibrated \texorpdfstring{$\beta$}{beta} values}
\label{app:beta}

The calibrated values vary little across budgets within a model (Table~\ref{tab:beta}). They are higher in the middle and late layer groups of the 13B model.

\begin{table}[h]
  \centering
  \caption{Calibrated $\beta$ for the early (1--10), middle (11--21) and late (22--32) layer groups, with original positions and conserved mass. $^\ddagger$AnchorPrune's selector with original positions and our bias; Qwen2.5-VL-7B's 28 layers are split into three groups in the same way.}
  \label{tab:beta}
  \small
  \begin{tabular}{lcccc}
    \toprule
    Model & Tokens & $\beta$ early & $\beta$ middle & $\beta$ late \\
    \midrule
    LLaVA-1.5-7B  & 32  & 0.75 & 0.75 & 0.75 \\
    LLaVA-1.5-7B  & 64  & 0.75 & 0.75 & 0.75 \\
    LLaVA-1.5-7B  & 128 & 0.75 & 0.75 & 1.00 \\
    LLaVA-1.5-7B  & 192 & 0.75 & 0.75 & 1.00 \\
    LLaVA-1.5-13B & 64  & 0.75 & 1.25 & 1.50 \\
    LLaVA-1.5-13B & 128 & 0.75 & 1.00 & 1.25 \\
    LLaVA-NeXT-7B & 160 & 1.00 & 0.75 & 0.75 \\
    LLaVA-NeXT-7B & 320 & 0.75 & 0.75 & 0.75 \\
    Qwen2.5-VL-7B$^\ddagger$ & 64, 128, 256 & 0.75 & 1.00 & 1.25 \\
    \bottomrule
  \end{tabular}
\end{table}

With compact positions (the ablation in Table~\ref{tab:ablation}), calibration selects much smaller values, (0.5, 0.25, 0.25), for both 32 and 64 tokens. Compact positions keep the kept tokens closer to the text than original positions do, which raises their attention, so less bias is needed to match the full model.

\paragraph{Robustness of calibration.}
We repeated the calibration with a second, disjoint set of 100 COCO images and, separately, with the prompt ``What is in this image?''. With 64 tokens, both variants select exactly the same values, $(0.75, 0.75, 0.75)$, so the results are unchanged. With 128 tokens, both lower the late-group value from 1.0 to 0.75, one step on the candidate grid, a range in which accuracy changes little (Table~\ref{tab:sens}).

\section{Fused implementation}
\label{app:fused}

\paragraph{Equivalence.}
The fused implementation of Section~\ref{sec:impl} produces the same answers as the explicit-mask implementation on 100 POPE questions, and the cache and position optimizations leave the first-token logits identical.

\paragraph{Latency breakdown.}
Table~\ref{tab:stage} splits the latency by stage. The explicit mask and per-layer position handling add about 15\,ms to every forward pass, in prefill and in each decoding step alike, which points to a fixed per-call overhead rather than to attention cost. The fused implementation removes it. With 16 generated tokens, end-to-end time drops from 703.9\,ms to 513.6\,ms.

\begin{table}[h]
  \centering
  \caption{Per-stage latency (ms) on LLaVA-1.5-7B with 64 tokens, POPE, one A40, mean of 100 images. This timing run is separate from Table~\ref{tab:latency}; end-to-end times differ by less than 3\,ms.}
  \label{tab:stage}
  \small
  \begin{tabular}{lcccc}
    \toprule
    Stage & AnchorPrune & CDPruner & \method{}, explicit mask & \method{}, fused \\
    \midrule
    Vision encoder               & 11.5 & 34.0  & 10.6  & 10.8 \\
    Selection, mass, preparation & 12.5 & 24.7  & 13.2  & 13.7 \\
    LLM prefill                  & 34.0 & 34.5  & 49.8  & 35.1 \\
    Per decoding step            & 28.8 & 29.0  & 42.9  & 29.1 \\
    End-to-end                   & 89.1 & 124.1 & 118.6 & 91.2 \\
    \bottomrule
  \end{tabular}
\end{table}

\section{Complete MME scores}
\label{app:mme}

The main text reports MME perception only. The cognition part has 260 questions in four subtasks, three of which have only 40 questions, so its score moves by tens of points between nearby configurations. For example, \method{} with 64 tokens scores 368.9 on cognition, above the full model's 355.7. Table~\ref{tab:mme} lists perception, cognition and total for completeness.

\begin{table}[h]
  \centering
  \caption{MME on LLaVA-1.5-7B: perception / cognition / total.}
  \label{tab:mme}
  \resizebox{\linewidth}{!}{%
  \begin{tabular}{lccccc}
    \toprule
    Tokens & VisionZip & SCOPE & AnchorPrune & CDPruner & \method{} \\
    \midrule
    576 (full) & -- & -- & -- & -- & 1505.1 / 355.7 / 1860.8 \\
    192 & 1441.8 / 333.6 / 1775.4 & 1466.6 / 342.1 / 1808.8 & 1458.4 / 342.9 / 1801.2 & 1447.3 / 338.9 / 1786.3 & 1493.3 / 351.8 / 1845.1 \\
    128 & 1433.2 / 324.3 / 1757.5 & 1441.6 / 330.4 / 1772.0 & 1445.4 / 328.2 / 1773.6 & 1437.2 / 338.2 / 1775.4 & 1478.7 / 333.9 / 1812.6 \\
    64  & 1363.3 / 324.3 / 1687.6 & 1398.0 / 304.6 / 1702.7 & 1423.8 / 318.9 / 1742.7 & 1403.4 / 306.4 / 1709.8 & 1467.6 / 368.9 / 1836.5 \\
    32  & -- & 1371.9 / 285.4 / 1657.2 & 1388.0 / 311.8 / 1699.8 & 1382.8 / 304.3 / 1687.1 & 1469.0 / 329.3 / 1798.3 \\
    \bottomrule
  \end{tabular}}
\end{table}

\section{Sensitivity and additional ablations}
\label{app:sens}

These runs use the similarity-weighted mass (threshold 0.8) with original positions on LLaVA-1.5-7B, 64 tokens and an anchor minimum of 10; only the listed setting changes (Table~\ref{tab:sens}). The values are comparable within this table, whose reference (97.59) corresponds to the 98.08 of Table~\ref{tab:ablation} with an anchor minimum of 5. Accuracy is flat for $\beta$ between 0.75 and 1.25 and for $\gamma$ between 0.5 and 1.0, and drops only at $\beta=1.5$.

\begin{table}[h]
  \centering
  \caption{Sensitivity, average retention (\%) over the four main benchmarks.}
  \label{tab:sens}
  \small
  \begin{tabular}{lc}
    \toprule
    Setting & Avg.\ (\%) \\
    \midrule
    $\beta=0.75$                    & 97.39 \\
    $\beta=1.0$ (reference)         & 97.59 \\
    $\beta=1.25$                    & 97.54 \\
    $\beta=1.5$                     & 95.54 \\
    $\beta$ calibrated per layer group & 97.59 \\
    $\gamma=0.5$                    & 97.50 \\
    $\gamma=1.0$                    & 97.46 \\
    Anchors also receive mass       & 97.74 \\
    \bottomrule
  \end{tabular}
\end{table}

Anchors receiving mass is part of the final conserved-mass definition, which reaches 98.08 (Table~\ref{tab:ablation}).

\paragraph{Other selectors.}
Adding the same bias and original positions to AnchorPrune's selector lowers its retention from 96.37\% to 95.72\%. Adding them to SCOPE's selector raises it from 95.53\% to 97.00\%. Section~\ref{sec:analysis} relates this to how closely kept tokens resemble the tokens they represent.

\section{Attention on POPE and cluster statistics}
\label{app:popeattn}

\begin{figure}[t]
  \centering
  \includegraphics[width=0.75\linewidth]{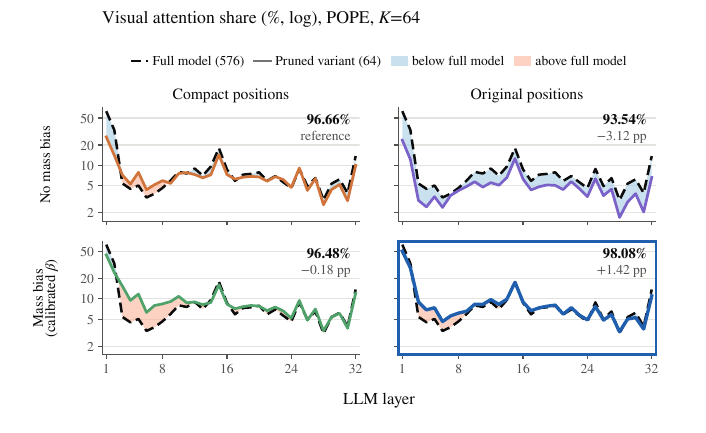}
  \caption{Visual attention share of the last prompt token on POPE (LLaVA-1.5-7B, 64 tokens, 200 questions), in the layout of Figure~\ref{fig:coupling}a. The retention in each cell is the average over the four main benchmarks, as in Figure~\ref{fig:coupling}.}
  \label{fig:coupling_pope}
\end{figure}

The POPE curves in Figure~\ref{fig:coupling_pope} match the GQA curves of Figure~\ref{fig:coupling}a. Averaged over layers, \method{} deviates from the full model by 1.34 percentage points, against 2.50 for the mass bias alone, 2.73 for the selector alone and 3.93 for original positions alone. In the first two layers, the full model places 63.0\% and 33.2\% of its attention on vision. The selector alone reaches 26.3\% and 14.1\%, original positions alone 23.5\% and 12.2\%, the mass bias alone 44.5\% and 24.5\%, and \method{} 50.4\% and 28.6\%.

\begin{table}[h]
  \centering
  \caption{Clusters formed by assigning each pruned token to its nearest kept token (GQA, 200 questions, 64 tokens, conserved mass).}
  \label{tab:cluster}
  \small
  \begin{tabular}{lccc}
    \toprule
    Selector & Mean max mass & Gini of masses & Mean cosine distance to representative \\
    \midrule
    AnchorPrune & 98.4  & 0.570 & 0.417 \\
    Our selector & 183.0 & 0.599 & 0.213 \\
    \bottomrule
  \end{tabular}
\end{table}

Our selector does not produce more balanced clusters; its largest clusters are even bigger (Table~\ref{tab:cluster}). What differs is how well each kept token represents its cluster: pruned tokens are about twice as close to their representative. The mass bias assumes that a kept token can stand in for its cluster, which holds far better under coverage-based selection.

\section{LLaVA-NeXT diagnostics}
\label{app:next}

All runs use LLaVA-NeXT-7B with 160 tokens on the same 1,000 GQA and 1,000 TextVQA questions (Table~\ref{tab:nextdiag}). ``Similarity mass'' is the similarity-weighted mass with threshold 0.8 and $\beta=1$ (Section~\ref{sec:ablation}).

\begin{table}[h]
  \centering
  \caption{Diagnostics on LLaVA-NeXT-7B, 160 tokens.}
  \label{tab:nextdiag}
  \small
  \begin{tabular}{lcc}
    \toprule
    Configuration & GQA & TextVQA \\
    \midrule
    AnchorPrune* & 58.70 & 54.77 \\
    SCOPE        & 58.40 & 54.45 \\
    \midrule
    Our selector, compact positions, no bias      & 58.40 & 52.85 \\
    \quad + similarity mass bias, compact positions & 59.60 & 53.56 \\
    \quad + original positions, no bias             & 22.30 & 29.55 \\
    \quad + original positions + similarity mass bias & 49.70 & 44.37 \\
    \qquad same, $\beta$ calibrated (1.5 / 1.25 / 1.5) & 56.30 & 50.54 \\
    \qquad same, count mass with anchors           & 56.70 & 48.76 \\
    \qquad same, mass assigned within each view only & 46.10 & 43.16 \\
    \midrule
    Original positions + conserved mass, calibrated (\method{}) & 58.80 & 51.04 \\
    Interpolated positions ($\alpha=0.5$) + conserved mass, calibrated & 58.90 & 52.94 \\
    Compact positions + conserved mass, calibrated & 57.90 & 52.68 \\
    AnchorPrune* selector + our positions and bias & 55.60 & 49.09 \\
    \bottomrule
  \end{tabular}
\end{table}

\paragraph{Failure mode.}
With original positions and no bias, many answers ignore the requested format, for example ``The image is in black and white.'' for a one-word question.

\paragraph{Attention by view.}
Table~\ref{tab:nextattn} splits the visual attention share between the global view and the crops (GQA and TextVQA, 200 questions each, averaged over 32 layers).

\begin{table}[h]
  \centering
  \caption{Visual attention share (\%) on LLaVA-NeXT-7B: global view / crops.}
  \label{tab:nextattn}
  \small
  \begin{tabular}{lcc}
    \toprule
    Configuration & GQA & TextVQA \\
    \midrule
    Full model                                     & 2.35 / 7.93 & 2.10 / 7.33 \\
    Our selector + original positions, no bias     & 1.20 / 5.15 & 1.11 / 4.87 \\
    Compact positions + conserved mass, calibrated & 2.72 / 8.55 & 2.74 / 8.73 \\
    \bottomrule
  \end{tabular}
\end{table}
\paragraph{Position variants.}
Table~\ref{tab:nextpos} keeps the mass bias and changes only the positions. All rows use the 1,000 GQA and 1,000 TextVQA questions of Table~\ref{tab:nextdiag} and the full MME (2,374 questions). The calibrated $\beta$ is (0.5, 0.25, 0) for compact and per-view positions.
 
\begin{table}[h]
  \centering
  \caption{Position variants on LLaVA-NeXT-7B, 160 tokens. Per view: original positions on the global view, compact positions on the crops. Unparseable: MME answers that are neither yes nor no.}
  \label{tab:nextpos}
  \small
  \begin{tabular}{lllcccc}
    \toprule
    Selector & Positions & Mass bias & GQA & TextVQA & MME perc. & Unparseable \\
    \midrule
    AnchorPrune*               & compact  & none                  & 58.70 & 54.77 & 1463.4 & 13 \\
    Our selector (\method{})   & original & conserved, calibrated & 58.80 & 51.04 & 1445.0 & 21 \\
    \midrule
    AnchorPrune*               & compact  & similarity, $\beta=1$ & 58.40 & 54.26 & 1423.0 & 8 \\
    AnchorPrune*               & compact  & conserved, calibrated & 59.30 & 54.12 & 1465.7 & 7 \\
    Our selector               & per view & conserved, calibrated & 58.90 & 52.60 & 1475.5 & 9 \\
    Our selector, $\lambda=2$  & compact  & similarity, $\beta=1$ & 59.40 & 54.11 & 1448.1 & 7 \\
    Our selector, $\lambda=3$  & compact  & similarity, $\beta=1$ & 59.70 & 53.74 & 1447.1 & 8 \\
    \bottomrule
  \end{tabular}
\end{table}

\section{POPE by split}
\label{app:popesplit}

CDPruner's higher POPE F1 comes with answering ``yes'' more often (Table~\ref{tab:popesplit}). Half of POPE's questions ask about objects that are present, yet the full model answers ``yes'' to only 42--44\% of all questions, so its recall is 79.2\%. CDPruner raises the yes rate to 45--49\% and recall to 84.4\%. Its precision falls on every split, most on the adversarial split, whose absent objects co-occur most often with the image content (85.4\% against 89.9\% for the full model). The gain in recall outweighs this loss, so CDPruner has the highest F1 on all three splits. Of the three pruning methods, \method{} stays closest to the full model in yes rate on every split.

\begin{table}[h]
  \centering
  \caption{POPE by split on LLaVA-1.5-7B with 64 tokens (\%). Yes = fraction of ``yes'' answers.}
  \label{tab:popesplit}
  \small
  \begin{tabular}{llccccc}
    \toprule
    Method & Split & Accuracy & Precision & Recall & F1 & Yes \\
    \midrule
    \multirow{3}{*}{Full model}  & random      & 88.21 & 97.46 & 79.20 & 87.39 & 41.89 \\
                                 & popular     & 87.27 & 94.44 & 79.20 & 86.15 & 41.93 \\
                                 & adversarial & 85.17 & 89.93 & 79.20 & 84.23 & 44.03 \\
    \midrule
    \multirow{3}{*}{AnchorPrune} & random      & 88.42 & 96.04 & 80.87 & 87.80 & 43.40 \\
                                 & popular     & 87.07 & 92.31 & 80.87 & 86.21 & 43.80 \\
                                 & adversarial & 84.10 & 86.46 & 80.87 & 83.57 & 46.77 \\
    \midrule
    \multirow{3}{*}{CDPruner}    & random      & 89.93 & 95.55 & 84.40 & 89.63 & 45.53 \\
                                 & popular     & 88.47 & 91.87 & 84.40 & 87.98 & 45.93 \\
                                 & adversarial & 85.00 & 85.43 & 84.40 & 84.91 & 49.40 \\
    \midrule
    \multirow{3}{*}{\method{}}   & random      & 88.52 & 96.79 & 80.40 & 87.84 & 42.82 \\
                                 & popular     & 86.77 & 92.13 & 80.40 & 85.87 & 43.63 \\
                                 & adversarial & 84.67 & 87.90 & 80.40 & 83.98 & 45.73 \\
    \bottomrule
  \end{tabular}
\end{table}

\section{Qualitative examples}
\label{app:qual}

\begin{figure}[ht]
  \centering
  \includegraphics[width=\linewidth]{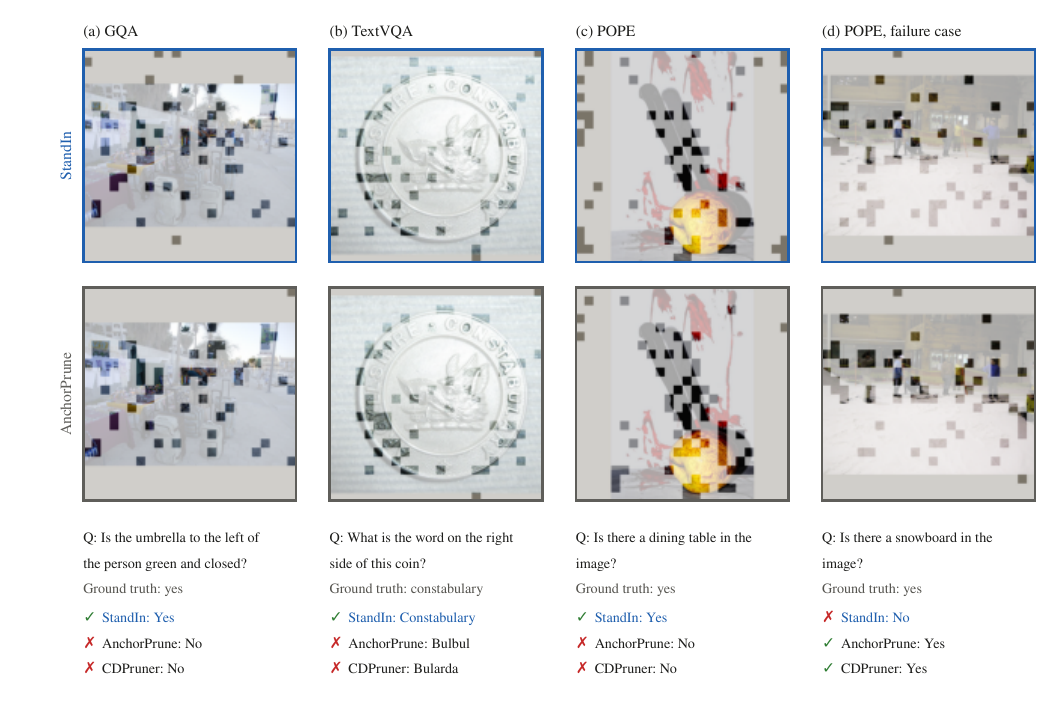}
  \caption{Qualitative examples on LLaVA-1.5-7B with 64 visual tokens. For each question, the image shows the 64 tokens kept by \method{} and by AnchorPrune. (a)--(c)~Questions from GQA, TextVQA and POPE that \method{} answers correctly while both AnchorPrune and CDPruner do not; (d)~a POPE question that both baselines answer correctly while \method{} does not. For TextVQA, the ground truth is the majority human answer.}
  \label{fig:examples}
\end{figure}

With 64 tokens, \method{} is right while both AnchorPrune and CDPruner are wrong on 561 GQA questions; the reverse happens on 401. On TextVQA, counting only questions scored fully right or fully wrong, the numbers are 124 and 117. Excluding cases where the predicted and reference answers contain one another, such as ``12 febrero 2013'' and ``2013'', leaves 83 and 72. On POPE, counting each split separately, the numbers are 131 and 194. The reverse group is larger here, consistent with \method{} answering ``yes'' less often than the baselines (Appendix~\ref{app:popesplit}); Figure~\ref{fig:examples}d is a present object that \method{} misses. For Figure~\ref{fig:examples} we drew, with a fixed seed, one question at random from the first group of each benchmark (using the filtered TextVQA group) and one failure case from the second groups of all three benchmarks combined.

\end{document}